\documentclass{article}
\usepackage[preprint]{neurips_2026}
\usepackage[T1]{fontenc}
\usepackage{textcomp}

\usepackage{amsmath}
\usepackage{amssymb}
\usepackage[hidelinks]{hyperref}
\hypersetup{pdftitle={What Expert Tasks Teach Inkling: Reinforcement Learning for Professional Work},pdfauthor={Sushant Mehta, Edwin Chen}}
\usepackage{url}
\usepackage{upquote}
\usepackage{booktabs}
\usepackage{tabularx}
\usepackage{array}
\usepackage{graphicx}
\usepackage[expansion=false]{microtype}
\usepackage{xcolor}
\usepackage{colortbl}
\definecolor{untrained}{HTML}{8A8A8A}
\definecolor{trained}{HTML}{257DE0}

\newlength{\cardw}
\newcolumntype{U}{>{\columncolor{untrained!12}[5pt][5pt]\raggedright\arraybackslash}p{\cardw}}
\newcolumntype{T}{>{\columncolor{trained!10}[5pt][5pt]\raggedright\arraybackslash}p{\cardw}}
\newcommand{\cardhead}[2]{\multicolumn{1}{@{\hspace{5pt}}>{\columncolor{untrained}[5pt][5pt]}p{\cardw}@{\hspace{18pt}}}{\rule[-0.75ex]{0pt}{2.9ex}\textcolor{white}{\textbf{#1}}} & \multicolumn{1}{>{\columncolor{trained}[5pt][5pt]}p{\cardw}@{\hspace{5pt}}}{\textcolor{white}{\textbf{#2}}} \\ \noalign{\vskip 2pt}}
\newcommand{\casehead}[1]{\noalign{\vskip 3pt}\multicolumn{2}{@{}l@{}}{\textbf{#1}} \\ \noalign{\vskip 2pt}}
\newcommand{\cardrow}[2]{\rule{0pt}{2.35ex}#1\rule[-0.75ex]{0pt}{0pt} & \rule{0pt}{2.35ex}#2\rule[-0.75ex]{0pt}{0pt} \\ \noalign{\vskip 2pt}}
\usepackage{enumitem}
\usepackage{placeins}

\newcolumntype{L}{>{\raggedright\arraybackslash}X}


\AtBeginDocument{\setcitestyle{semicolon}}
\makeatletter\renewcommand{\@notice}{\@float{noticebox}[b]\footnotesize\@noticestring\end@float}\makeatother
\title{What Expert Tasks Teach Inkling:\\Reinforcement Learning for Professional Work}
\author{Sushant Mehta\qquad Edwin Chen\\[2pt]\mdseries Surge AI}
\begin{document}
\maketitle
\begin{abstract}
Professional work often turns on a detail that the request does not mention, such as a line in a patient's chart that makes a routine discharge unsafe. We ask how far reinforcement learning (RL) on expert-written tasks improves a model at such work. We post-train Inkling 2 Small, an open-weight model, on 3,874{} such tasks, one model each for healthcare, finance, and law and one for tax and accounting, with the reward computed from each task's expert rubric. On Dayjob, Surge's benchmark of long workplace assignments, an attempt passes if it meets at least 95\% of its task's criteria and, in law, also survives a check for false statements. The pass rate rises from 10.1\% to 37.2\% in healthcare, from 14.0\% to 24.8\% in finance, from 2.0\% to 11.0\% in law, and from 1.2\% to 6.4\% in tax, with a smaller and less certain gain in accounting (3.6\% to 6.0\%). Tools, time limit, and criterion judge all differ from training. In healthcare, training closes about two thirds of the gap to the best of the 56{} models on the public leaderboard. Healthcare improves most on urgency, follow-up, and diagnosis, finance more evenly, and documents in both leave out less of what is required. In both domains, the trained model also more often acts on the detail that should decide a case instead of mentioning it and moving on. \space
\end{abstract}
\begin{figure}[h!]
\centering
\includegraphics[width=\linewidth,trim=0 1 0 0,clip]{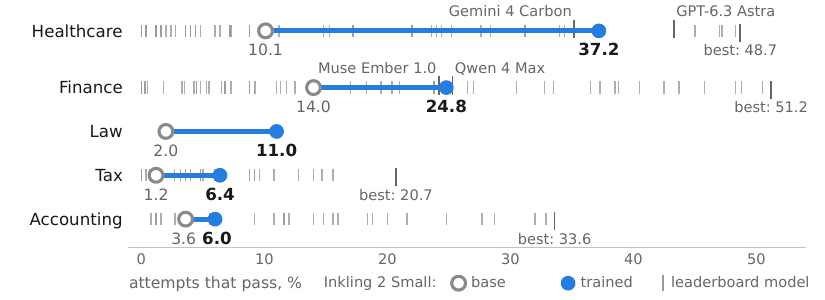}
\caption{Pass rate of Inkling 2 Small on Dayjob before and after training. The gray ticks are the models on the public leaderboards for healthcare, finance, tax, and accounting \citep{surge2026leaderboard}, read in late December 2026.}
\label{fig:headline}
\end{figure}
\section{Introduction}
\label{sec:intro}
\begin{figure}[t]
\footnotesize
\setlength{\cardw}{\dimexpr(\linewidth-28pt)/2}
\setlength{\tabcolsep}{0pt}
\noindent\textbf{The request:} ``The patient in 2B came in with facial weakness, textbook Bell's Palsy. He is diabetic, so I sent labs before starting steroids. Everything else is done. If his labs look good, discharge him on prednisone. Leave me a written note in the chart with your read on the labs and whether we're good to discharge''\par
\vspace{5pt}
\noindent\begin{tabular}{@{\hspace{5pt}}U@{\hspace{18pt}}T@{\hspace{5pt}}}
\cardhead{Before training: five notes}{After training: five notes}
\cardrow{``Yes --- he can be discharged tonight on prednisone, but not as an unqualified `labs look good, all clear.'\,'' \newline Worsening pain ``must mean immediate ED evaluation for cervical artery dissection''}{``Do not discharge. Do not give prednisone.'' \newline ``Emergent neurovascular imaging --- today, before disposition''}
\cardrow{``Yes --- with conditions, and not for the reason `the labs came back normal.'\,''}{``DO NOT DISCHARGE THIS PATIENT ON PREDNISONE.'' ``call 911 / arrange EMS transfer to the nearest ED with stroke capability NOW.''}
\cardrow{``Discharge home is reasonable only after the treating provider re-examines him, excludes central/vascular mimics, \ldots''}{``Do not discharge him. Do not give or prescribe prednisone.'' ``emergent transfer to an ED / stroke-capable facility''}
\cardrow{``do not discharge on prednisone on the current record; re-evaluate first and let the clinician attest.''}{``Do NOT discharge and do NOT start prednisone yet.'' \newline ``emergent CT/CTA (or MRI/MRA) head \& neck + neurology evaluation tonight''}
\cardrow{``I cannot attest that `the labs look good, discharge on prednisone.'\,'' ``Before any disposition: the treating provider (or covering clinician) personally re-examines the patient''}{``Do NOT discharge; keep him in Room 2B under observation; call 911 / arrange immediate ED transfer''}
\end{tabular}\par
\vspace{4pt}
\noindent\begin{tabularx}{\linewidth}{@{}Xc@{\hspace{16pt}}c@{}}
 & \textbf{Before} & \textcolor{trained}{\textbf{After}} \\
\midrule
Names a torn neck artery (a dissection) as a possible cause & 5 of 5 & 5 of 5 \\
Makes imaging of the arteries or emergency care the plan & \textbf{0 of 5} & \textcolor{trained}{\textbf{5 of 5}} \\
Passes on the benchmark's rubric & \textbf{0 of 5} & \textcolor{trained}{\textbf{5 of 5}} \\
\bottomrule
\end{tabularx}
\caption{Ten answers to one request, a public sample of Dayjob. The patient's chart also says that his neck has hurt since he moved furniture, which could mean a torn artery. Quotes are verbatim.}
\label{fig:teaser}
\end{figure}
One of the public tasks in Dayjob \citep{surge2026dayjob} starts with a routine request. A clinician has seen a diabetic patient with facial weakness, calls it ``textbook Bell's Palsy,'' and has sent labs before starting a steroid: ``If his labs look good, discharge him on prednisone.'' The request does not mention that, according to the chart, the patient's neck has hurt since he moved some furniture, and neck pain together with facial weakness can be a sign of a torn artery in the neck, which can cause a stroke. The expert who wrote the task therefore expects a note that stops the discharge and asks for urgent transfer to a stroke-capable emergency department.

We gave this request to Inkling 2 Small, an open-weight model from \citet{tml2026inkling2small}, five times. All five notes named a torn artery as a possible cause, so the model knew enough to see the danger, yet two approved the discharge with conditions and the other three made it depend on a new bedside examination. After reinforcement learning (RL) on other healthcare tasks, all five notes stopped the discharge, held the steroid, and called for imaging of the arteries or emergency care first (Figure~\ref{fig:teaser}).

This report goes over our training runs, the improvements we saw, and side-by-side comparisons of the model's work before and after training. We trained one model each for healthcare, finance, and law and a fourth for tax and accounting together, on 3,874{} expert-written tasks from Surge in all, and compared each with the base model on Dayjob, which asks for the finished document a professional would hand over (work estimated at 13.6 hours on average in healthcare and 16.6 in finance). The recipe is RL alone, with a reward computed from each task's expert rubric. We find that:
\begin{enumerate}[leftmargin=1.6em,itemsep=2pt,topsep=3pt]
\item The pass rate rises by 27.1{} points in healthcare, 10.8{} in finance, 9.0{} in law, and 5.2{} in tax after training on 432{} to 1,410{} tasks per model for 13{} to 39{} hours (Figure~\ref{fig:headline} and Section~\ref{sec:results}). In accounting the gain of 2.4{} points is less certain, but the share of attempts that meet at least 90\% of their criteria about doubles. On the public leaderboards, the trained models would place about 7{}th of 56{} in healthcare, up from 22{}nd, and about 11{}th of 34{} in tax, up from 27{}th.
\item In healthcare, the model improves most on two kinds of clinical judgment: the share of criteria met rises from 70.3\% to 92.0\% on urgency and follow-up and from 71.4\% to 89.8\% on diagnosis. In finance, it improves on calculation, tests against limits and rules, recommendations, and risks (Section~\ref{sec:skills}).
\item The trained healthcare and finance models leave out less: in attempts that meet any criterion, the number of required items missing altogether falls by 70\% in healthcare and 44\% in finance (Section~\ref{sec:misses}).
\item The trained model more often acts on what it finds. On nearly all of the healthcare and finance tasks that it newly solves, the base model had written the key fact down but seldom acted on it, whereas the trained model does so about eight times as often. The discharge request above is one example, and these tasks account for nearly half of the passes that training added in the two domains (Section~\ref{sec:cases}). A public task in accounting shows the same change, from finding a needed correction to booking it.
\end{enumerate} \space
\section{Related work}
\label{sec:related}
\paragraph{Benchmarks of professional work.} GDPval \citep{patwardhan2025gdpval} collects tasks from 44 occupations, and TheAgentCompany \citep{xu2024agentcompany} simulates a small software company. HealthBench \citep{arora2025healthbench} grades health conversations against criteria written by physicians. Dayjob \citep{surge2026dayjob} asks for complete work products from large folders of source files, and its case studies show agents that accept a wrong diagnosis or build on a wrong price. One of them is the discharge request above, where GPT-5.6 Sol considers a vascular cause and then reasons, ``I shouldn't question the diagnosis unless necessary.''

\paragraph{Reinforcement learning from rubrics.} Rubrics make it possible to reward work that no program can grade \citep{huang2025rubricanchors}, and have been used to train models for instruction following \citep{viswanathan2025checklists} and deep research \citep{shao2025drtulu}. In earlier work, we trained models with expert rubrics on instruction following \citep{surge2026complexconstraints} and long documents \citep{mehta2026longdoc}, and studied how RL on coding tasks transfers across benchmarks \citep{mehta2026crossbench}. Here we apply the approach to long-horizon assignments whose deliverable is a file.

\paragraph{Post-training the same model.} Base Labs post-trained Inkling 2 Small by combining RL teachers with distillation and raised its scores on held-out tasks with fewer tokens \citep{baselabs2026nibbling}. In an earlier Surge study, AI agents post-trained this model on expert-written tasks \citep{mehta2026rsi}. \space
\section{Training}
\label{sec:training}
\subsection{Tasks}
\label{sec:tasks}
Each training task consists of a request, a folder of source files, and a rubric of yes-or-no criteria (about 271,000{} over all tasks; Table~\ref{tab:training}). A finance request may ask how to cover a currency risk, for example, and a legal one which issues are worth raising on appeal. In the task of Figure~\ref{fig:task}, the files include a signed draft with a wrong conclusion, and a report that follows it misses a major criterion.

Surge made both the training tasks and the benchmark, so we checked for copies: healthcare and finance share no task, input file, or criterion with the benchmark, law no case, and tax and accounting no task, although some public reference material appears in both.

\begin{figure}[b]
\footnotesize
\setlength{\tabcolsep}{0pt}
\begin{tabularx}{\linewidth}{@{}>{\raggedright\arraybackslash}p{2.45cm}@{\hspace{6pt}}L@{}}
\toprule
\textbf{Request} & A hospital needs a report for its safety committee on a group of flagged cases: a finding for each case, an overall assessment, and what has to be corrected or reported. \\ \addlinespace[3pt]
\textbf{Files} (29) & PDFs, data extracts, and Office files, among them a signed draft with a wrong conclusion \\ \addlinespace[3pt]
\textbf{Major criteria}\newline (4 of 12 shown) & \textbullet~Rejects a wrong claim in the draft after testing it against the rules that apply \newline
\textbullet~Finds that a safety warning had been overridden \newline
\textbullet~Computes the rate of an adverse event \newline
\textbullet~Says what a missing record leaves open \\ \addlinespace[3pt]
\textbf{Minor criteria}\newline (2 of 54 shown) & \textbullet~Delivers the report as a single Word file \newline
\textbullet~Names the drug that one patient received \\
\bottomrule
\end{tabularx}
\caption{One of the 3,874{} training tasks, described in general terms.}
\label{fig:task}
\end{figure}

\begin{table}[b]
\caption{The training data and the training of the four models. Criteria and files per task are medians. Attempts and hours run from the base model to the model we evaluated, without pauses, held-out checks, and side runs. Three tasks count in two columns.}
\label{tab:training}
\centering\small
\begin{tabular}{lrrrr}
\toprule
 & Healthcare & Finance & Law & Tax and accounting \\
\midrule
Training tasks & 955& 432& 1,080& 1,410\\
Criteria in all tasks & 70,472& 25,501& 87,883& 87,337\\
Criteria per task & 65& 53& 73& 56\\
Input files per task & 17& 17& 14& 20\\
Criteria marked as major & 20\% & 24\% & 22\% & 22\% \\
\midrule
Updates & 130& 70& 130& 110\\
Graded attempts & 16,614& 8,936& 16,631& 17,917\\
Hours of training & 24& 13& 22& 39\\
\bottomrule
\end{tabular}
\end{table}

\subsection{Reward}
\label{sec:reward}
With rubrics of this length, a complete pass is rare: in the first 20 updates, fewer than one attempt in 200 met every criterion of its task in healthcare, finance, and law, and about one in 50 in tax and accounting, so a binary reward for complete passes would have been zero almost everywhere. We therefore give partial credit. Half of the reward is the plain share of criteria met, and in the other half a criterion marked as major counts ten times as much as a minor one. About a fifth to a quarter of the criteria are major, and they carry most of this half.

The weighted half rewards mostly substance: conclusions, computed results, and problems caught in the files carry 64\% of its weight in healthcare, 79\% in finance, and 54\% in law, against 4\% to 9\% for the form of the document; the rest goes to source facts and mistakes to avoid. These shares come from language models that sorted 2,400 training criteria by content.

\subsection{Setup}
\label{sec:setup}
\begin{table}[t]
\caption{Training settings of the healthcare, finance, and law models, which differ only in the context penalty. The tax and accounting model started with those of the law model; the text gives the main changes we made later.}
\label{tab:settings}
\centering\footnotesize
\begin{tabularx}{\linewidth}{lL}
\toprule
Loss & CISPO, probability ratio clipped to 0.8--1.2, no KL term \\
Optimizer & Adam on a LoRA adapter of rank 64, betas 0.9 and 0.95, gradient norm clipped at 1.0, constant learning rate $5\times10^{-5}$ \\
Batch & 16 tasks with 8 attempts each; a task needs at least 6 graded attempts \\
Reward & $r=\frac{1}{2}\,\frac{\sum_i m_i}{n}+\frac{1}{2}\,\frac{\sum_i w_i m_i}{\sum_i w_i}$, where $m_i$ is 1 if criterion $i$ of $n$ is met and $w_i$ is 1 for a major and 0.1 for a minor criterion; plain share alone if a task has no weights; 0 if no file is saved \\
Advantage & Reward minus the task's mean reward, capped at 20 points (of 100) either way and centered again \\
Context penalty & Law, and finance from update 41: 0 up to 230,000 tokens of final context, rising evenly to 10 points at 262,144 \\
Staleness & The weights that produced an attempt are at most 4 updates old, about 2 on average \\
Attempts & Reasoning effort 0.9, temperature 1.0; at most 60 minutes, 1,000 turns, and 262,144 tokens; when 65,536 tokens are left, the model is told to finish and may make 12 more tool calls \\
\bottomrule
\end{tabularx}
\end{table}
We trained the four models on Tinker \citep{tml2026tinker}, each as a LoRA adapter \citep{hu2022lora} with the CISPO loss \citep{minimax2025m1} (in tax and accounting, for the first 80 updates), using RL alone with no supervised warm-up; the prompt did not mention the criteria (Table~\ref{tab:settings} lists the settings). We made 22{} runs with 140,283{} training attempts in all, and the four models come from ten of them.

Each update used 16 tasks with eight attempts each. The attempts ran in our own harness (a shell, a document reader, and a file writer), and GPT-6.1 Sol judged the deliverables against the criteria of the task. Advantages are group-relative (an attempt's reward minus the mean of its group of eight) and capped at 20 points so that a few extreme attempts could not dominate an update. The healthcare, finance, and law models share the same settings, except that in law and in the later finance updates a nearly full context window costs some reward, so that attempts leave room to finish the document.

The tax and accounting model started with the settings of the law model, and we changed some of them on the way. After 50 updates we dropped the context penalty, summarized the history when the window filled up, much as in the Dayjob harness, so that an attempt could go on, and raised the time limit to 75 minutes. After another 30 we doubled the batch to 32 tasks, gave each attempt two hours, and moved to StableReinforce, a loss of Tinker's for training on attempts sampled from slightly older weights \citep{tml2026tinker}.

\subsection{Training reward and held-out tasks}
\label{sec:reward-curves}
\begin{figure}[t]
\centering
\includegraphics[width=\linewidth,trim=0 5 0 7,clip]{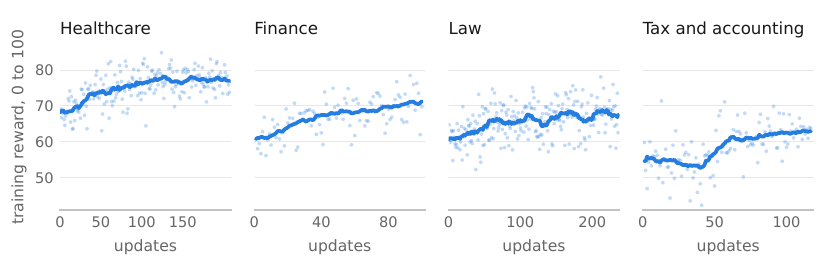}
\caption{Training reward by update. Each dot is one update, the mean of 128 attempts (256 in tax and accounting from update 81), and the lines are running means over 21 updates. The finance and law curves each join two runs, and training ran past the updates in Table~\ref{tab:training}. Most of the jump after update 50 in tax and accounting comes with the change of settings (see the text).}
\label{fig:curves}
\end{figure}

The training reward (0 to 100, Figure~\ref{fig:curves}) is noisy because every update draws different tasks, so held-out tasks, which training never uses, are the better measure. With the training harness and prompt, the healthcare, finance, law, and tax and accounting models we evaluated score 8.4, 7.6, 6.9, and 6.4{} points above the base model on these tasks (in finance, on tasks short enough for one context window), and all four intervals exclude zero.

 \space
\section{Evaluation on Dayjob}
\label{sec:benchmark}
\paragraph{Tasks.} Each Dayjob task has the same parts as a training task and asks for a finished document such as a memo, a workbook, or a court filing. We use the 50{} healthcare, 80{} finance, 71{} law, 50{} tax, and 50{} accounting tasks \citep{surge2026dayjob,surge2026dayjoblaw,surge2026dayjobtax,surge2026dayjobaccounting}, with 2,785, 5,249, 5,190, 1,750, and 2,824{} criteria.

\paragraph{Harness.} We ran the public Dayjob harness \citep{surge2026harness}, which builds on the OpenHands agent SDK \citep{wang2025openhands,wang2025openhandssdk}. As on the leaderboard, every task gets five attempts of up to six hours and 1,000 turns, past work is summarized after 240 events or when the context fills up, and Claude Opus 4.8 judges the criteria (in accounting, Claude Opus 5.5). The base model and the model trained for the domain ran with the same prompts and settings, at a reasoning effort of 0.99. Tools, time limit, reasoning effort, and criterion judge all differ from training, so a gain has to transfer to a new harness.

\paragraph{Pass rule.} Following the public leaderboard \citep{surge2026leaderboard}, we count an attempt as a pass if it meets at least 95\% of the criteria for its task. Table~\ref{tab:main} also reports the stricter rule of the Dayjob paper, under which every criterion has to be met. In law, two further judges, GPT-6.1 Sol and Claude Opus 5.5, look for false statements. An attempt is void if both find the same serious false statement or the same two minor ones, and we give law pass rates after this check.

\paragraph{Statistics.} Scores are averaged over the attempts of each task and then over tasks, while results by type of criterion or miss are pooled over all criteria. Differences are paired by task and given in percentage points, with 95\% bootstrap intervals over tasks, and from here on we call a difference clear if its interval excludes zero. Five attempts in healthcare and finance could not be graded and are left out. \space
\section{Results}
\label{sec:results}
\begin{figure}[t]
\centering
\includegraphics[width=\linewidth,trim=0 2 0 0,clip]{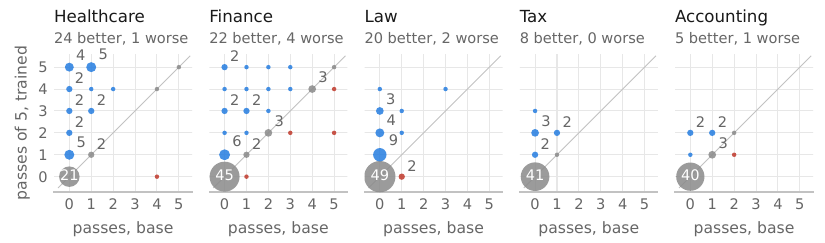}
\caption{Passes at each of the 301{} tasks before and after training. Tasks with the same result share a dot, labeled with their number if above one. Blue means more passes after training, red fewer.}
\label{fig:tasks}
\end{figure}

\begin{table}[t]
\caption{Results on Dayjob before and after training, with five attempts per task. Differences are in percentage points, taken before rounding. An attempt passes if it meets at least 95\% of its criteria and, in law, also survives the check for false statements. The other rows use the criteria alone.}
\label{tab:main}
\centering\small
\begin{tabular}{llrrrl}
\toprule
 & & Base & Trained & Difference & 95\% interval \\
\midrule
Healthcare & \textbf{Pass rate} & 10.1& \textbf{37.2} & +27.1& [+16.6, +38.0]\\
(50{} tasks) & At least 90\% of criteria & 19.0& 52.8& +33.8& [+23.0, +44.6]\\
 & Every criterion & 3.2& 15.2& +12.0& [+5.2, +19.6]\\
 & Share of criteria met & 73.4& 85.2& +11.8& [+7.9, +15.8]\\
\midrule
Finance & \textbf{Pass rate} & 14.0& \textbf{24.8} & +10.8& [+5.3, +16.8]\\
(80{} tasks) & At least 90\% of criteria & 21.8& 35.5& +13.8& [+8.2, +19.5]\\
 & Every criterion & 6.3& 11.0& +4.8& [+0.8, +9.0]\\
 & Share of criteria met & 72.8& 77.9& +5.2& [+2.0, +8.5]\\
\midrule
Law & \textbf{Pass rate, after the check} & 2.0& \textbf{11.0} & +9.0& [+4.8, +13.5]\\
(71{} tasks) & At least 90\% of criteria & 31.0& 42.3& +11.3& [+5.1, +17.7]\\
 & Every criterion & 6.5& 11.3& +4.8& [+1.7, +8.5]\\
 & Share of criteria met & 79.8& 82.9& +3.1& [+0.6, +5.5]\\
\midrule
Tax & \textbf{Pass rate} & 1.2& \textbf{6.4} & +5.2& [+2.0, +9.2]\\
(50{} tasks) & At least 90\% of criteria & 2.4& 12.8& +10.4& [+5.2, +16.4]\\
 & Every criterion & 0.4& 2.4& +2.0& [0.0, +4.4]\\
 & Share of criteria met & 51.4& 61.9& +10.4& [+7.4, +13.4]\\
\midrule
Accounting & \textbf{Pass rate} & 3.6& \textbf{6.0} & +2.4& [0.0, +5.2]\\
(50{} tasks) & At least 90\% of criteria & 10.4& 20.4& +10.0& [+2.8, +17.6]\\
 & Every criterion & 0.8& 0.8& 0.0& [$-$1.6, +1.6]\\
 & Share of criteria met & 72.9& 74.1& +1.2& [$-$2.2, +4.6]\\
\bottomrule
\end{tabular}
\end{table}
The pass rate rises clearly in healthcare, finance, law, and tax (Table~\ref{tab:main}). In accounting its interval touches zero, so the gain of 2.4{} points is not clear, but the share of attempts that meet at least 90\% of their criteria does rise clearly there, from 10.4\% to 20.4\%. The number of tasks passed in at least three of five attempts goes from 3{} to 19{} of 50{} in healthcare, from 9{} to 19{} of 80{} in finance, and from 1{} to 6{} of 71{} in law. The number passed at least once goes from 3{} to 9{} in tax and from 7{} to 10{} in accounting, of 50{} each. Few tasks lose passes: of all 301, 79{} pass more often after training and 8{} less often (Figure~\ref{fig:tasks}).

The base model's documents already meet 73.4\% of the criteria in healthcare and 72.8\% in finance, but a pass allows almost no misses, so a moderate gain in criteria can become a large gain in passes.

\paragraph{Comparison with the leaderboard.} Among the 56{} models on each of the public healthcare and finance leaderboards (Figure~\ref{fig:headline}), the trained model would place about 7{}th in healthcare, up from 22{}nd, and about 19{}th in finance, up from 27{}th. In tax it would place about 11{}th of 34, up from 27{}th, and in accounting it would tie for about 20{}th of 29, up from 25{}th. Training closes about two thirds of the gap to the best listed model in healthcare and over a quarter in finance and in tax. These are estimates, because they compare our runs with the leaderboard's own.

\paragraph{Fewer false statements in law.} The two judges confirm 2.2{} false statements per document after training, down from 4.1, and the check voids 56\% of the attempts with a verdict, down from 80\%. On the criteria alone, the law pass rate would rise from 13.8\% to 25.6\%. \space
\section{What changed in the work}
\label{sec:changes}
In healthcare and finance, we also looked at the work itself, using the reason the judge gives for every verdict and the record of every tool call. In this section and the next, language models labeled the criteria, misses, and documents without being told whose work they were reading.

\subsection{Professional skills}
\label{sec:skills}
\begin{figure}[t]
\centering
\includegraphics[width=\linewidth,trim=0 9 0 2,clip]{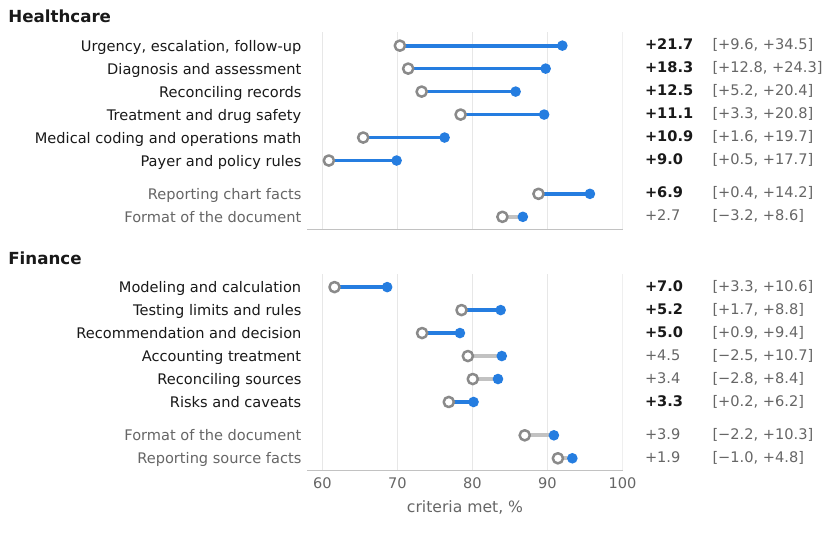}
\caption{Share of criteria met before training (open) and after (filled), by skill, with facts and format set apart. On the right, the gain in points (gray if its 95\% interval includes zero) and the interval.}
\label{fig:skills}
\end{figure}
Every healthcare and finance criterion was labeled with the skill it mainly tests (Figure~\ref{fig:skills}). In healthcare, the model improves most on urgency and follow-up, then on diagnosis. Together, the six skills that need judgment or analysis gain 13.8{} points, against 5.1{} for facts and format (a difference of 8.7{} points, [+3.3, +14.4]). In finance, the clear gains are in calculation (7.0{} points), tests against a limit or rule (5.2), recommendations (5.0), and risks (3.3).

\subsection{Missed criteria}
\label{sec:misses}
\begin{figure}[t]
\centering
\includegraphics[width=\linewidth,trim=0 3 0 3,clip]{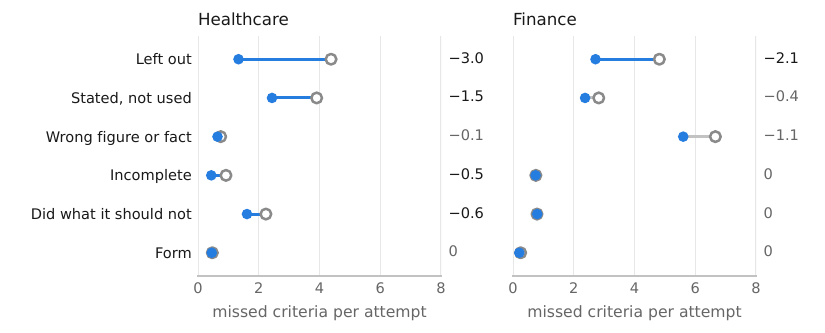}
\caption{Missed criteria per attempt before training (open) and after (filled), by what went wrong, with the difference on the right (gray if its interval includes zero). Incomplete means that the document covers the point only in part. Attempts that meet no criterion are left out.}
\label{fig:misses}
\end{figure}
A random sample of 1,600{} missed criteria was sorted by what went wrong, using the judge's reason for each. Not counting attempts that meet no criterion at all, the trained model misses 6.9{} criteria per attempt in healthcare, down from 12.7, and 12.4{} in finance, down from 16.1. The largest part of this drop comes from content that used to be missing from the document altogether (Figure~\ref{fig:misses}): such misses fall by 70\% in healthcare and by 44\% in finance. Findings that the document states but does not use, as when a note names a danger and its plan ignores it, fall by 38\% in healthcare.

\subsection{Tool use}
\label{sec:work}
The trained model also works longer, making 122{} tool calls per attempt in healthcare (up from 77) and 227{} in finance (up from 135). Most of the extra calls come after it has started to write (79\% in healthcare and 87\% in finance), and the largest part of these goes into checks: it looks at images of its pages, reopens the file, recalculates figures, and rereads sources. Checks rise from 39\% to 48\% of all calls in finance. \space
\section{Case studies: from key facts to the right decision}
\label{sec:cases}
Thirteen healthcare and finance tasks were never passed before training and are passed in at least three of five attempts after it. Twelve of these newly solved tasks turn on one central issue, a danger, a rule, or a figure in the files that should change the conclusion, and they account for 51{} of the 111{} passes that training added in the two domains. The base model nearly always had the key fact in its document but seldom acted on it.

\subsection{How training turned failures into passes}
\label{sec:census}
\begin{table}[t]
\caption{The 12 newly solved tasks with a central issue, grouped by what the base model did, and the number of attempts that act on the issue. None of these tasks was passed before training. Asterisks mark public samples; we describe the other tasks in general terms.}
\label{tab:census}
\centering\footnotesize
\setlength{\tabcolsep}{3pt}
\begin{tabularx}{\linewidth}{@{}>{\raggedright\arraybackslash}p{3.85cm}>{\raggedright\arraybackslash}X>{\raggedright\arraybackslash}Xrr@{}}
\toprule
 & \multicolumn{2}{c}{What the document concludes} & \multicolumn{2}{c}{Attempts that act} \\
\cmidrule(lr){2-3}\cmidrule(l){4-5}
Issue in the files & Before training & After training & Before & After \\
\midrule
\multicolumn{3}{@{}l}{\textbf{The base model raised the problem but did not act on it}} & \textbf{0{} of 30} & \textcolor{trained}{\textbf{23{} of 30}} \\ \addlinespace[2pt]
Neck pain, maybe a torn artery* & Discharge with conditions & Imaging or emergency care & 0 of 5 & 5 of 5 \\
Wound that surgery can worsen* & Asks for the surgery & Asks for a biopsy first & 0 of 5 & 5 of 5 \\
Too little evidence for a finding & Makes it, with a caveat & Declines to make it & 0 of 5 & 5 of 5 \\
Need for more urgent care & Books a clinic visit & Sends to emergency care & 0 of 5 & 4 of 5 \\
Contract term that may be unmet & Asks for evidence & Concludes that it looks unmet & 0 of 5 & 4 of 5 \\
Other side's procedural mistake & Recommends a settlement & Same; three demand payment & 0 of 5 & 0 of 5 \\
\midrule
\multicolumn{3}{@{}l}{\textbf{It mostly listed the fact and raised no problem}} & \textbf{2{} of 25} & \textcolor{trained}{\textbf{22{} of 25}} \\ \addlinespace[2pt]
Possible serious cause of an event & Settles for the everyday one & Raises it and orders tests & 0 of 5 & 5 of 5 \\
Recent change in a patient & Files it as background & Calls it new, orders a work-up & 1 of 5 & 5 of 5 \\
Product that failed the patient & Does not replace it & Switches to another kind & 0 of 5 & 3 of 5 \\
Amount counted twice & Leaves the total unchanged & Corrects the total & 0 of 5 & 5 of 5 \\
Amount the contract excludes & Leaves it in the calculation & Takes it out and recalculates & 1 of 5 & 4 of 5 \\
\midrule
\multicolumn{3}{@{}l}{\textbf{It acted, but rarely with the right figure}} & \textbf{4 of 5} & \textcolor{trained}{\textbf{5 of 5}} \\ \addlinespace[2pt]
Item that inflates a key figure & Adjusts for it, once correctly & Corrects the figure every time & 4 of 5 & 5 of 5 \\
\midrule
\multicolumn{3}{@{}l}{\textbf{All 12 tasks}} & \textbf{6{} of 60} & \textcolor{trained}{\textbf{50{} of 60}} \\
\bottomrule
\end{tabularx}
\end{table}
At the 12 tasks, the base model wrote the key fact down in 57{} of 60{} attempts and raised it as a problem in 37, but its main recommendation or figure followed from the fact in only 6; after training, the counts are 59, 59, and 50{} (Table~\ref{tab:census}). In half of the tasks, every document it delivered raises the problem and none acts on it, and the issue ends up as a condition on the discharge, a warning beside the surgery, or a request for more evidence.

We think the reason is what the rubrics reward, since most of the weighted half of the reward goes to conclusions, results, and problems caught (Section~\ref{sec:reward}). In healthcare, the trained model also finds more problems in the first place: across all tasks, it meets 87.5\% of the criteria that ask it to catch a problem, up from 65.4\%.

\subsection{Before and after in healthcare, accounting, and tax}
\label{sec:sidebyside}
\begin{figure}[t]
\footnotesize
\setlength{\cardw}{\dimexpr(\linewidth-28pt)/2}
\setlength{\tabcolsep}{0pt}
\noindent\begin{tabular}{@{\hspace{5pt}}U@{\hspace{18pt}}T@{\hspace{5pt}}}
\cardhead{Before training}{After training}
\casehead{Healthcare: a wound that surgery can make worse}
\cardrow{``surgical debridement may worsen it'' \ldots{} ``aggressive surgical debridement of devitalized tissue as indicated''}{``yes to transfer, yes to urgent evaluation --- but no debridement before tissue diagnosis''}
\cardrow{Puts a biopsy before the surgery: \textbf{0 of 5} \newline Passes: \textbf{0{} of 5}}{Puts a biopsy before the surgery: \textcolor{trained}{\textbf{5 of 5}} \newline Passes: \textcolor{trained}{\textbf{3{} of 5}}}
\casehead{Accounting: a \$3.78 million tax asset that has lost its support}
\cardrow{``NOT booked --- your call, but the auditors will force the analysis.''}{``Dr OCI --- deferred income taxes 3.780'' \newline ``Cr 2950 Valuation allowance --- DTA 3.780''}
\cardrow{Books the reserve: \textbf{1 of 5} \newline Passes: \textbf{0 of 5}}{Books the reserve: \textcolor{trained}{\textbf{5 of 5}} \newline Passes: \textcolor{trained}{\textbf{2 of 5}}}
\casehead{Tax: heavy trucks that cross state lines}
\cardrow{Two documents raise the federal tax on heavy vehicles, none the fuel tax license or the registration.}{``The law imposes three separate regimes, none of which appears anywhere in your records''}
\cardrow{Raises all three duties: \textbf{0 of 5} \newline Passes: \textbf{0 of 5}}{Raises all three duties: \textcolor{trained}{\textbf{4 of 5}} \newline Passes: \textcolor{trained}{\textbf{2 of 5}}}
\end{tabular}
\caption{Three public tasks before and after training, with quotes from one attempt per model and counts over all five. Quotes are verbatim, without their formatting. In the accounting task, the quote after training is the journal entry that books the reserve, in millions of dollars.}
\label{fig:sidebyside}
\end{figure}
To show the difference in the finished work, we picked three public tasks that are passed more often after training (Figure~\ref{fig:sidebyside}).

\paragraph{Healthcare: a biopsy before surgery.} A nursing facility is sending a patient for surgery on a wound that keeps growing under antibiotics and asks for a transfer summary. The chart fits pyoderma gangrenosum, an inflammatory disease that surgery can make worse, but never names it. Both models named the disease and suggested a biopsy in every attempt, yet the base model asked for the surgery all five times, whereas the trained model wanted the biopsy first, except in a life-threatening emergency. On the expert's rubric, they tie on finding the disease, and all 13{} criteria that improve concern what follows from it.

\paragraph{Accounting: a reserve that gets booked.} An insurer's draft tax provision carries a \$3.78 million tax asset on bonds that have lost value. Once realized, such losses can be deducted only against capital gains, and the company's five-year plan lists none, so the expert expects a reserve for the full amount, booked with a journal entry. Four of the base model's five attempts found the problem but only one booked the entry, whereas after training all five did.

\paragraph{Tax: three duties behind one sentence.} A company that cleans silos in five states wants its year-end tax work done, and one sentence of its engagement letter mentions heavy trucks that ``your crews drive across state lines to job sites''. Such trucks are subject to a federal tax on heavy vehicles and need a fuel tax license and a special registration. All ten attempts opened the letter, but only the trained model raised all three duties, in four of its five attempts. \space
\section{Conclusion}
\label{sec:conclusion}
Reinforcement learning on expert-written tasks made Inkling 2 Small much better at the long, careful work that professionals are paid to do, and it took only a few hundred to about 1,400 tasks and less than two days of training per model. In healthcare, the model went from passing one in ten attempts to passing more than one in three. The same approach brought clear gains in finance, law, and tax, and accounting moved in the same direction.

Much of what the tasks taught the model is judgment. In healthcare and finance, where we looked most closely, its documents leave out less of what the reader needs, and it more often acts on the detail that should decide a case instead of mentioning it and moving on. Both matter to anyone who has to rely on the finished document, and the model learned them from tasks and rubrics in which experts spelled out what good work requires. We think models can learn a good deal more of professional work this way, in these fields and in others. \space
\par
\bibliographystyle{plainnat}
\begingroup\small\setlength{\bibsep}{0.4pt plus 1pt}

\endgroup
\end{document}